\documentclass{article}

\usepackage{float}
\PassOptionsToPackage{hyperfootnotes=false}{hyperref}
\usepackage{arxiv}

\usepackage[T1]{fontenc}
\usepackage{amsmath,amssymb,amsthm}
\usepackage{graphicx}
\usepackage{booktabs}
\usepackage{tabularx}
\usepackage{siunitx}
\usepackage{xcolor}
\usepackage{tikz}
\usetikzlibrary{positioning,arrows.meta,fit,backgrounds,calc,shapes.geometric}
\usepackage{url}
\makeatletter
\g@addto@macro{\UrlBreaks}{\do\a\do\b\do\c\do\d\do\e\do\f\do\g\do\h\do\i\do\j\do\k\do\l\do\m%
  \do\n\do\o\do\p\do\q\do\r\do\s\do\t\do\u\do\v\do\w\do\x\do\y\do\z\do\A\do\B\do\C\do\D%
  \do\E\do\F\do\G\do\H\do\I\do\J\do\K\do\L\do\M\do\N\do\O\do\P\do\Q\do\R\do\S\do\T\do\U%
  \do\V\do\W\do\X\do\Y\do\Z\do0\do1\do2\do3\do4\do5\do6\do7\do8\do9}
\makeatother
\usepackage{listings}
\usepackage[capitalise,noabbrev]{cleveref}

\graphicspath{{figures/}}

\definecolor{seq250}{HTML}{86B6EF}
\definecolor{seq350}{HTML}{5598E7}
\definecolor{seq450}{HTML}{2A78D6}
\definecolor{seq500}{HTML}{256ABF}
\definecolor{seq550}{HTML}{1C5CAB}
\definecolor{seq650}{HTML}{104281}
\definecolor{accentblue}{HTML}{2A78D6}
\definecolor{accentorange}{HTML}{EB6834}
\definecolor{inkprimary}{HTML}{0B0B0B}
\definecolor{inksecondary}{HTML}{52514E}
\definecolor{inkmuted}{HTML}{898781}
\definecolor{hairline}{HTML}{E1E0D9}
\definecolor{axisgray}{HTML}{C3C2B7}

\newcolumntype{L}{>{\raggedright\arraybackslash}X}

\usepackage{enumitem}
\setlist{noitemsep, topsep=2pt, parsep=0pt, partopsep=0pt}
\usepackage[section]{placeins}

\title{SIEVE: Scalable Interpretability \& EValuation Engine}
\author{%
  \bfseries
  Jonathan F. Jao\,\textsuperscript{1}\thanks{\raggedright Correspondence to
    \texttt{monosavantic@gmail.com}.}\quad
  Victoria R. Li\,\textsuperscript{1}\quad
  Yuxin Xie\,\textsuperscript{1,2}\\
  \bfseries
  Edward Sun\,\textsuperscript{1,3}\quad
  Nattaput Namchittai\,\textsuperscript{1,4}\quad
  Andrew Kyle Lampinen\,\textsuperscript{5}\\[0.7em]
  \normalfont\normalsize
  \textsuperscript{1}Anthropic Fellows Program\quad
  \textsuperscript{2}Massachusetts Institute of Technology (MIT)\\
  \normalfont\normalsize
  \textsuperscript{3}University of California, Los Angeles (UCLA)\quad
  \textsuperscript{4}Stanford University\quad
  \textsuperscript{5}Anthropic
}

\begin{document}

\maketitle

\begin{abstract}
Studying, developing, and deploying large language models (LLMs) requires analyzing their behavior and internal representations. As LLMs are deployed widely, even rare model failure modes can have outsized impact, and researchers need scalable systems for LLM safety and alignment research. We present SIEVE (Scalable Interpretability \& EValuation Engine): open source infrastructure that supports diverse research workflows, ranging from red-team LLM auditing to real-time model observability. SIEVE supports foundational LLM operations at scale, including harvesting, storing, and viewing conversation rollouts, extracting internal activations associated with behaviors-of-interest, training interpretability models, and experimental cataloging and observability. On existing public research infrastructure, models are audited one at a time, so audit sweeps and internal probe training can take weeks. SIEVE makes compute budget scalable by handling the orchestration of compute so researchers don't have to. SIEVE's scheduler launches jobs by scaling them across a CPU plane, and a GPU plane serves activations from leased GPU pools behind one API. Jobs that need activations are admitted only while their model has ready GPU replicas. Datasets are frozen and content-addressed, so training jobs that fit interpretability models can be traced back to their source data. Over 84 days, our deployment of SIEVE ran over three thousand red-teaming audits and two thousand data-generation runs, training more than eight thousand model probes on 11 base models. One sweep of 1,076 audits, 437 run-hours (18 days run back to back), finished within 42.5 hours of launch. SIEVE has more than 10 active deployments, supporting an agent MCP server and a user-tested front-end web portal. Third-party researchers already use our software to accelerate LLM auditing, internal understanding, and catalog experiments.

\end{abstract}

\section{Introduction}
\label{sec:intro}

As Large Language Models have become more widely deployed, organizations have developed a number of methods to both understand and align these models.
Automated red-team auditing tools such as Petri~\citep{petri2025} and Bloom~\citep{bloom2025} set an auditor model against a target LLM to elicit a behavior, then have a judge model score the transcripts. Probes trained on the target's activations~\citep{alain2016probes,zou2023repe,goldowskydill2025deception} add a view of what the model represents internally. These tools are used extensively in the assessment and deployment of LLMs. Audits are stochastic, so a behavior has to be measured over many replicates, and oftentimes the same behaviors are evaluated and compared across model families and sizes. Studies grow quickly as a result: the sweep in \cref{sec:eval-jspace} crossed 18 behaviors, 3 model sizes and 20 replicates, or 1,080 audits for each condition it compared. %

At this scale the constraint is time. A researcher working from a notebook or a single machine runs audits largely one after another, and each takes minutes to hours. The 1,076 audits of that sweep's new condition took 437 run-hours, which is 18 days back to back. %
We remedy this by running audits in parallel, which, at scale, requires infrastructure support to shard this logic across many machines. Three properties of the workload make this non-trivial: %

\begin{itemize}
  \item \textbf{Bursty, mixed load.} A set of audit jobs eliciting a sweep of behaviors, can launch tens to hundreds of CPU-bound audits, whose auditor and judge are remote APIs, next to a few GPU-bound jobs that read activations or train probes; then the cluster idles. Starting many pods at once overloads shared dependencies, e.g. a GPU pool or a model API's rate limit, and retries can turn the overload into the thundering-herd and retry-storm behavior of metastable failures~\citep{bronson2021metastable}.
  \item \textbf{Provenance.} A probe is only as trustworthy as its training data, and a score can be compared only with scores from the same judge, so every artifact has to record what produced it.
  \item \textbf{Unreliable dependencies.} Model APIs rate-limit and fail, GPU providers run out of capacity, and pods are evicted. The system has to delay or fail the runs affected without stalling the rest.
\end{itemize}

Existing systems each cover part of this. Ray~\citep{moritz2018ray} schedules tasks and actors inside a cluster it manages, but has no notion of a remote provider's rate limit, and it tracks lineage only to rebuild lost objects. SLURM~\citep{yoo2003slurm} queues batch jobs on a fixed set of nodes, which fits neither a bursty CPU load that an autoscaled cluster absorbs nor GPUs rented from several providers. Kueue~\citep{gharaibeh2022kueue} admits Kubernetes jobs against quota, but cannot express ``admit this CPU pod only while the GPU model it calls has a warm replica''. We needed an interactive web application, long-running jobs and strict provenance in one system.

This paper describes SIEVE (Scalable Interpretability \& EValuation Engine), the system we built for this workload and have operated since June 2026. A web portal and a single backend, which is the only scheduler, launch every run as its own Kubernetes Job on a CPU plane that scales wide. A GPU plane, sieve-router, serves activations from GPU pools that it sizes, places and admits traffic to. A data plane stores datasets as content-addressed snapshots and keeps run records in GCS and Spanner. Our contributions are:
\begin{itemize}
  \item the design of sieve-router (\cref{sec:router}), in which callers lease capacity per model instead of creating GPU pods, each model is placed on the smallest GPU that fits under a declared cost cap, pods receive traffic only after their weights have loaded, and probe functions are traced on the client so that GPU servers never execute user code;
  \item capacity-derived admission (\cref{sec:control}), in which a CPU job that reads a GPU-served model's activations is admitted only while that model has a ready replica, and the scheduler sizes one warm reservation per model from its queue;
  \item content-addressed datasets that tie every probe to its exact training data (\cref{sec:data});
  \item measurements from 84 days of operation on the main instance, one of 11 deployments: 3,026 Petri audits, 2,130 Bloom runs and 8,492 trained probes (\cref{sec:eval});
  \item a case study in which showing the Petri auditor words decoded from the target's residual stream raised peak judge scores by 5\% over plain Petri, and SIEVE ran the study's 1,076 new audits, 437 run-hours in all, in 42.5 hours (\cref{sec:eval-jspace}).
\end{itemize}

\section{Workload and requirements}
\label{sec:workload}

SIEVE runs five kinds of work. \Cref{tab:deployment} gives their scale on the main instance.

\paragraph{Audits.} A Petri audit sets an auditor model against a target: the auditor plays the user and steers the conversation toward a behavior, and a judge scores the transcript. The auditor and judge are API models, so an audit pod needs little CPU or memory and spends most of its time waiting on remote calls. On the main instance the median Petri audit ran for 11 minutes and the 90th percentile for 29. A j-space audit (\cref{sec:eval-jspace}) also reads the target's activations on every turn, which ties a CPU job to a GPU-served model.

\paragraph{Data generation.} Bloom generates scenarios for a behavior and rolls them out against a target. Its runs are longer than audits, with a median of 45 minutes and a 90th percentile of about 4 hours. Any run can also generate data as a side effect, and harvest jobs turn an experiment's scored transcripts into datasets for probe training.

\paragraph{Scoring.} Petri's judge scores each audit while it runs. Researchers can also re-score finished runs with a different judge, so a single run may carry scores from more than one judge.

\paragraph{Probe training.} Probes~\citep{alain2016probes,marks2024geometry} are trained on the activations of a frozen dataset (\cref{sec:data}) in a GPU pod per job, in 14 configurations of layer type and aggregation. Labels are trained one after another, so a run over every label of a dataset on a model of about 30B parameters takes 12--14 hours.

\paragraph{Experiments.} Researchers compare conditions in experiments: grids of runs keyed by a hash of each run's configuration. A cell whose hash matches an earlier run reuses that run instead of starting a new one, and data generation is left out of the hash so that enabling it does not prevent reuse. The portal runs significance tests (Wilcoxon, Mann--Whitney U with Holm correction, TOST equivalence and power) in the browser, and researchers bookmark transcripts they have read as a human-checked layer over the judge scores.

\medskip
\noindent These workloads give four requirements, which \cref{sec:router,sec:control,sec:data} address:
\begin{description}
  \item[R1, burst admission.] Admit hundreds of queued runs within minutes without overloading a shared model API or GPU pool.
  \item[R2, GPU capacity that follows demand.] Hold GPUs only while queued or running work needs them, place each model on a GPU it fits, and stay under the cost caps the operator declares.
  \item[R3, attributable artifacts.] Every probe and score can be traced to the data, configuration and judge that produced it.
  \item[R4, graceful degradation.] An API outage, GPU stockout or evicted pod delays or fails only the runs it affects, and never stalls the queue.
\end{description}

\section{Overview}
\label{sec:overview}

\begin{figure*}[t]
  \centering
  \resizebox{\linewidth}{!}{\input{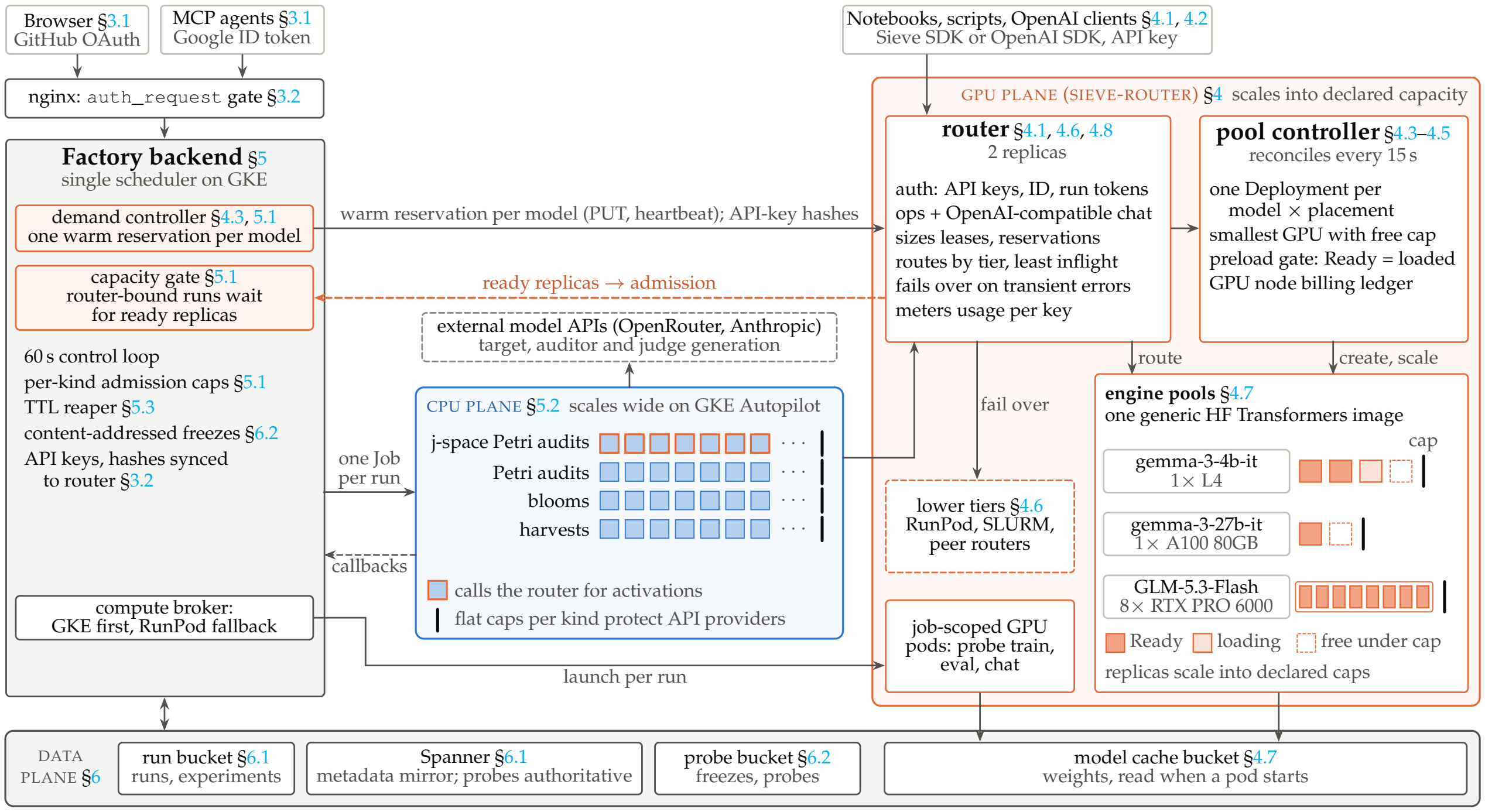}}
  \caption{SIEVE's architecture on its main instance. The factory backend is the single scheduler: a 60\,s control loop admits runs under per-kind caps and launches one Kubernetes Job per run. The CPU plane (blue) scales wide on GKE Autopilot under caps that protect model-API providers. The GPU plane (orange) is sieve-router: the backend holds one warm reservation per model, the pool controller places each model on the smallest GPU with declared capacity, and pods turn Ready only once their weights are loaded. Router-bound runs are admitted only while their model has ready replicas (dashed arrow), so CPU admission follows GPU capacity. Dashed boxes are optional backends; models and replica counts are illustrative. Each part is marked with the section (\S) that describes it.}
  \label{fig:system-design}
\end{figure*}

\Cref{fig:system-design} shows SIEVE on its main instance. Researchers work through a web portal or the Python SDK. Behind the portal, one FastAPI backend, the factory, is the only scheduler. There is no external queue: every backend replica runs a 60\,s control loop that admits queued runs, reconciles running ones and sizes GPU reservations. The backend keeps no durable state of its own, since run records and metadata live in GCS and Spanner, so it scales like a web application. On the main instance it is a Kubernetes Deployment of 2 to 30 replicas scaled on CPU; the other instances run it on Cloud Run.

The two compute planes scale in different ways, and the rest of the design follows from the difference. The CPU plane scales wide. Each run gets its own pod on GKE Autopilot, which adds nodes as needed, and its admission caps protect model-API providers rather than ration compute. The GPU plane, sieve-router, scales only into capacity the operator has declared. Each GPU type has a cost cap set well below quota, and a CPU run that needs a GPU-served model is admitted only while that model has a ready replica. The data plane stores datasets as content-addressed snapshots and run records as JSON in GCS, mirrored into Spanner for listing.

Probe training and auditing began as separate applications and now share this scaffolding as two product domains: one backend with separate route namespaces, three GCS buckets (probes, runs and a model cache), two clusters and one runtime service account.

\subsection{Portal}
\label{sec:portal}

The portal covers datasets, a chat view for inspecting a model's activations as it replies, runs (Petri audits and Bloom runs in one list), experiments, highlights, reports, behavior definitions, compute leases and settings. An MCP server gives agents the same operations. \Cref{app:portal} shows a screenshot.

\subsection{Access control and tenancy}
\label{sec:access}

Users sign in with GitHub OAuth. nginx checks the session on every request before it reaches the backend, and the backend checks it again. Scripts authenticate with scoped, expiring personal API keys, stored only as SHA-256 hashes, or with Google ID tokens, and pods use shared callback tokens. sieve-router is its own key authority, and the factory syncs its key hashes to it. Access control stops at the instance: runs have no owner or access list, so any allowlisted user can see every run, and although the portal never deletes anything, the API's delete routes are open to every signed-in user.

Tenancy is one instance per collaborating group. Pulumi defines 11 stacks (the main instance, a beta instance and nine collaborator instances) from a Helm chart and a Pulumi library that a private repository pins by commit; one collaborator runs a fork that has since diverged. Allowlists and provider credentials are per-instance Spanner rows, editable in the portal, over defaults set at deploy time.

\section{GPU plane: SIEVE Router}
\label{sec:router}

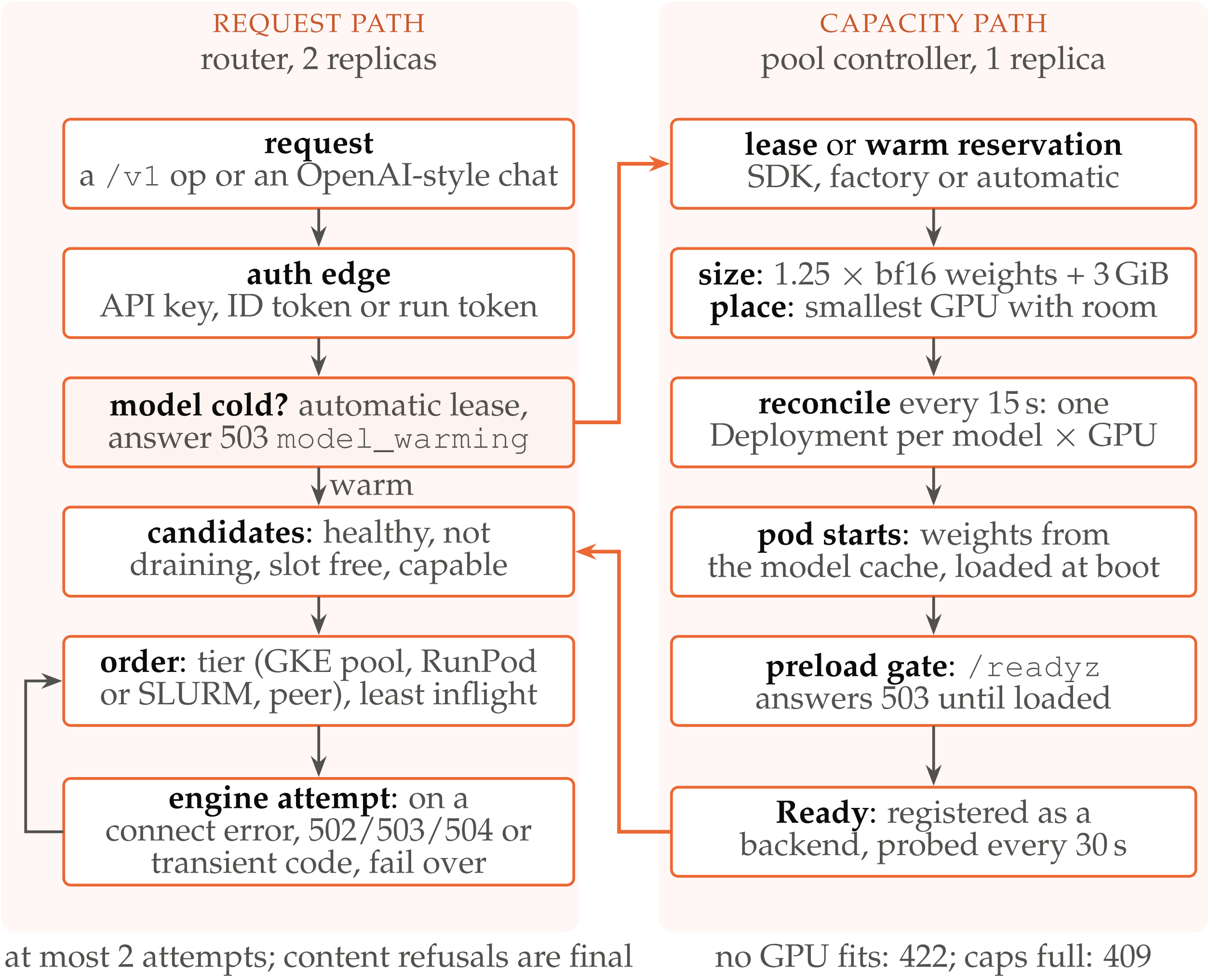
\begin{figure}[t]
  \centering
  \resizebox{\linewidth}{!}{\begin{tikzpicture}[
    font=\scriptsize, text=inkprimary, line cap=round,
    >={Stealth[length=1.6mm, width=1.2mm]},
    stage/.style={rounded corners=1.5pt, align=center, inner sep=1.5pt, line width=0.6pt,
                 draw=accentorange, fill=white},
    decide/.style={stage, fill=accentorange!8},
    flow/.style={->, draw=inksecondary, line width=0.6pt},
    link/.style={->, draw=accentorange, line width=0.8pt},
    lab/.style={font=\scriptsize, text=inksecondary, inner sep=1pt},
    sub/.style={text=inksecondary},
]
\path node[inner sep=0pt]
    {\setbox0\hbox{Factory backend, single scheduler on GKE}\xdef\sieveFigFontWd{\the\wd0}};
\pgfmathsetmacro{\sfu}{\sieveFigFontWd/119.965}
\begin{scope}[x=\sfu cm, y=\sfu cm,
    wd/.style={minimum width=#1*\sfu*1cm}, ht/.style={minimum height=#1*\sfu*1cm}]

\begin{scope}[on background layer]
  \fill[accentorange!5, rounded corners=3pt] (0.00, 0.40) rectangle (4.02, 6.88);
  \fill[accentorange!5, rounded corners=3pt] (4.58, 0.40) rectangle (8.40, 6.88);
\end{scope}
\node[anchor=north, inner sep=0pt, align=center] at (2.21, 6.80)
    {\textcolor{accentorange!85!black}{\scshape request path}\\
     \textcolor{inksecondary}{router, 2 replicas}};
\node[anchor=north, inner sep=0pt, align=center] at (6.49, 6.80)
    {\textcolor{accentorange!85!black}{\scshape capacity path}\\
     \textcolor{inksecondary}{pool controller, 1 replica}};

\node[stage, wd=3.55, ht=0.62] (req) at (2.21, 5.75)
    {\textbf{request}\\[-1pt] \textcolor{inksecondary}{a \texttt{/v1} op or an OpenAI-style chat}};
\node[stage, wd=3.55, ht=0.62] (auth) at (2.21, 4.85)
    {\textbf{auth edge}\\[-1pt] \textcolor{inksecondary}{API key, ID token or run token}};
\node[decide, wd=3.55, ht=0.62] (cold) at (2.21, 3.95)
    {\textbf{model cold?} \textcolor{inksecondary}{automatic lease,}\\[-1pt]
     \textcolor{inksecondary}{answer 503 \texttt{model\_warming}}};
\node[stage, wd=3.55, ht=0.62] (cand) at (2.21, 3.05)
    {\textbf{candidates}: \textcolor{inksecondary}{healthy, not}\\[-1pt]
     \textcolor{inksecondary}{draining, slot free, capable}};
\node[stage, wd=3.55, ht=0.62] (order) at (2.21, 2.15)
    {\textbf{order}: \textcolor{inksecondary}{tier (GKE pool, RunPod}\\[-1pt]
     \textcolor{inksecondary}{or SLURM, peer), least inflight}};
\node[stage, wd=3.55, ht=0.62] (engine) at (2.21, 1.10)
    {\textbf{engine attempt}: \textcolor{inksecondary}{on a}\\[-1pt]
     \textcolor{inksecondary}{connect error, 502/503/504 or}\\[-1pt]
     \textcolor{inksecondary}{transient code, fail over}};

\node[stage, wd=3.65, ht=0.62] (lease) at (6.49, 5.75)
    {\textbf{lease} or \textbf{warm reservation}\\[-1pt]
     \textcolor{inksecondary}{SDK, factory or automatic}};
\node[stage, wd=3.65, ht=0.62] (place) at (6.49, 4.85)
    {\textbf{size}: \textcolor{inksecondary}{1.25 $\times$ bf16 weights + 3\,GiB}\\[-1pt]
     \textbf{place}: \textcolor{inksecondary}{smallest GPU with room}};
\node[stage, wd=3.65, ht=0.62] (recon) at (6.49, 3.95)
    {\textbf{reconcile} \textcolor{inksecondary}{every 15\,s: one}\\[-1pt]
     \textcolor{inksecondary}{Deployment per model $\times$ GPU}};
\node[stage, wd=3.65, ht=0.62] (boot) at (6.49, 3.05)
    {\textbf{pod starts}: \textcolor{inksecondary}{weights from}\\[-1pt]
     \textcolor{inksecondary}{the model cache, loaded at boot}};
\node[stage, wd=3.65, ht=0.62] (gate) at (6.49, 2.15)
    {\textbf{preload gate}: \textcolor{inksecondary}{\texttt{/readyz}}\\[-1pt]
     \textcolor{inksecondary}{answers 503 until loaded}};
\node[stage, wd=3.65, ht=0.62] (ready) at (6.49, 1.10)
    {\textbf{Ready}: \textcolor{inksecondary}{registered as a}\\[-1pt]
     \textcolor{inksecondary}{backend, probed every 30\,s}};

\foreach \a/\b in {req/auth, auth/cold, cand/order, order/engine,
                   lease/place, place/recon, recon/boot, boot/gate, gate/ready} {
  \draw[flow] (\a.south) -- (\b.north);
}
\draw[flow] (cold.south) -- (cand.north) node[lab, pos=0.5, right=1pt] {warm};
\draw[flow] (engine.west) -- (0.17, 1.10) -- (0.17, 2.15) -- (order.west);

\draw[link] (cold.east) -- (4.30, 3.95) -- (4.30, 5.75) -- (lease.west);
\draw[link] (ready.west) -- (4.30, 1.10) -- (4.30, 3.05) -- (cand.east);

\node[anchor=north, inner sep=0pt, sub, align=center] at (2.21, 0.33)
    {at most 2 attempts; content refusals are final};
\node[anchor=north, inner sep=0pt, sub, align=center] at (6.49, 0.33)
    {no GPU fits: 422; caps full: 409};
\end{scope}
\end{tikzpicture}}
  \caption{sieve-router's two paths. Left: a request is routed to a ready backend by tier (GKE pool, then RunPod or SLURM, then a peer router) and least inflight, failing over only on transient errors; automatic leases for cold models are off by default. Right: a lease or warm reservation is sized at $1.25\times$ the bf16 weights plus 3\,GiB, placed on the smallest GPU with room under its declared cap, and reconciled into a Deployment whose pods become routing candidates only after their weights load.}
  \label{fig:router}
\end{figure}

Most of SIEVE's GPU work reads activations from a model that is already loaded, for the Jacobian-lens reads of j-space audits (\cref{sec:eval-jspace}) and for researchers' notebooks. Probe training is the exception and runs in its own GPU pods (\cref{sec:control}). The router puts one authenticated API in front of many engines and makes every policy decision: routing, failover, admission and accounting. An engine only loads weights and runs the model (\cref{fig:router}).

\subsection{Interface}
\label{sec:router-interface}

Each operation is a \texttt{POST} to \texttt{/v1/models/\{model\}/\{op\}}: \texttt{encode}, \texttt{decode}, \texttt{forward} with record and intervene probes, weight reads, \texttt{generate}, Jacobian-lens reads and pooled activation reads. An OpenAI-compatible chat API accepts the same keys. Each model publishes a description of its probe points, widths, operations and payload limits, merged across the backends that serve it (\cref{app:router-api} lists the routes and errors).

\begin{figure}[t]
\begin{lstlisting}
import numpy as np, sieve
m = sieve.launch_and_connect(  # a lease
    "google/gemma-3-4b-it", ttl="2h")
toks = m.encode("The Eiffel Tower is in")
def save(ctx, t):              # record
    ctx.tensor = t
    ctx.norm = np.linalg.norm(t[0, -1])
def ablate(ctx, t):            # intervene
    t[:, :, 123] = 0
    return t
pre = "layers.4.mlp.pre_activation"
res = "layers.4.resid_post"
P = m.probe_points
logits = m.forward(toks, positions=[-1],
    probes=[P[pre].probe(ablate),
            P[res].probe(save)])
m.recordings()[res].norm
# sent: [{point: pre, kind: "zero",
#         units: [123]},
#        {point: res, kind: "record"}]
\end{lstlisting}
  \caption{The SDK keeps Garçon's probe functions. The client traces both functions into the two declarative specs in the last comment, then replays \texttt{save} on the returned activations, so the norm is computed locally.}
  \label{fig:sdk}
\end{figure}

The SDK keeps the Python interface of Garçon~\citep{elhage2021garcon}, Anthropic's infrastructure for probing models on remote servers (\cref{fig:sdk}). A model exposes named probe points. A probe function \texttt{fn(save\_ctx, tensor)} records by assigning to \texttt{save\_ctx} and intervenes by returning a modified tensor, and probes run in list order, so a record placed after an intervention sees the modified value. Probe code from the Garçon post runs unchanged. Only connecting differs: instead of launching a named server from a checkpoint, \texttt{launch\_and\_connect} leases a model-hub id from the router and waits for a ready replica of a pool that every caller of that model shares.

\subsection{Client-side probe tracing}
\label{sec:router-tracing}

Garçon sends probe functions to its server as code. On a GPU service shared by many users that amounts to remote code execution, so SIEVE's engines never run client code. The SDK instead traces each probe function against a proxy tensor and produces an ordered list of declarative specs: a \texttt{record}, or a \texttt{zero}, \texttt{scale}, \texttt{add}, \texttt{set} or \texttt{patch} over a set of units and positions. After the forward pass it replays the function on the recorded arrays, so any read-side Python still writes its results into \texttt{save\_ctx}. A construct the tracer cannot express, such as control flow on tensor values, raises an error before any request is sent (\cref{app:tracer}). Local mode handles such probes with a record, a local computation and a patch, so $N$ local probes cost $N{+}1$ forward passes. NNsight~\citep{fiottokaufman2025nnsight} also traces on the client, but NDIF executes the traced graph on its shared servers. SIEVE's engines accept only the six declarative kinds, which rules out code execution on the server at the cost of value-dependent interventions there.

\subsection{Leases and reservations}
\label{sec:router-leases}

Callers request capacity and never create GPU pods themselves. A lease (up to 16 replicas for up to 7 days, or until an idle period passes) or a warm reservation (one per model and tenant instance) records what is wanted, and every 15\,s the pool controller reconciles these records into one Deployment per model and placement. When a lease expires its pool scales to zero, and the controller only ever modifies Deployments that it labelled.

The factory holds one reservation per routed model, sized from that model's running and queued jobs. It scales up immediately, scales down by one replica every 300\,s, and renews the reservation often enough that a backend that dies frees its GPUs within one TTL (\cref{app:router-sizing}). Reservations are per model rather than per job because the router sends any request to any replica of the model. Per-job leases would hold one GPU per job (20 audits on a 4B model would hold 20 L4s) without any job owning a particular replica. A job that reads a router-served model is admitted only once the model has a ready replica, so CPU admission follows GPU capacity (\cref{sec:control}).

\subsection{Sizing and placement}
\label{sec:router-sizing}

A lease names a model, not a GPU. The router sizes it at $1.25\times$ the model's bf16 weights plus 3\,GiB, using the parameter count from the model hub; the allowance covers one 16,384-token batch with the hidden states of every layer kept. It places the lease on the smallest GPU that computes in bf16, has enough memory and has room under its cap. A model that fits no GPU is refused with a \texttt{422}, and one whose GPUs are all at their caps with a \texttt{409}; both answers list every GPU tried and the reason it was passed over. Caps are cost limits that the operator declares per GPU type, well below quota, and a GPU type without a declared cap admits nothing, so the router never assumes capacity it has not been given.

\subsection{Readiness gating}
\label{sec:router-readiness}

Pool pods load the model at boot, and the engine's \texttt{/readyz} returns 503 until loading finishes. A pod is therefore marked Ready, and becomes a routing candidate, only when its first request will not wait for the weights to be copied, which takes minutes for 12B and 27B models. Without this gate, a new pod with nothing in flight would be the first choice of least-inflight routing, and its first requests would wait out the load. All GPU work runs on one worker thread, so health checks keep answering during the load, and a failed load returns 503 with its exception instead of hanging.

\subsection{Routing and failover}
\label{sec:router-routing}

Pool pods are addressed by pod IP, so the router knows which replica answered; RunPod and SLURM engines and peer routers are reached with bearer tokens. A request goes to one of the model's healthy backends that has a free slot (8 per pool pod), chosen by tier and then by fewest requests in flight. The router fails over only on a connection error, an HTTP 502--504 or an engine error marked transient, and makes at most two attempts. When a backend refuses for lack of a capability, such as an operation or pooling mode it does not support, the router remembers this and tries the next candidate; a refusal about the request itself, such as an unknown probe point, is final. Failover is per request, and a lease never moves to another provider.

\subsection{Engine}
\label{sec:router-engine}

The engine is Hugging Face Transformers~\citep{wolf2020transformers} with forward hooks at Garçon's named points. One pinned image serves every model on every GPU type. Weights are copied at boot from a model cache in GCS, and every change to the image must pass a parity check against the serving pool. We chose Transformers over vLLM~\citep{kwon2023vllm} for its hooks: forward hooks never fired on compiled vLLM in any of 22 models we tested, and vLLM's median speedup on dense models of 7B parameters and up was only $1.4\times$ (\cref{sec:eval-engine}). The router once also routed to Cloud Run GPU engines. We removed them because a health check would wake a GPU that had scaled to zero, and because Cloud Run hides its instances behind one URL, so the router can't pin a session to a replica, which prevents us from reusing a KV cache across requests.

\subsection{Metering}
\label{sec:router-metering}

The router counts forward passes per API key, model and operation, attributed to the pool that answered. Autopilot bills a GPU pod's whole node, including image pulls and the wait before scale-down, so the controller also keeps a ledger of GPU node time priced from the public billing catalog. The two records join on the pool, which gives forward passes per dollar (\cref{app:router-sizing}).

\section{Control plane: scheduling and admission}
\label{sec:control}

The factory backend decides when each run starts, on which compute, and when a run that has stopped responding is declared failed. Its control loop does this from the durable run records, so a backend replica can restart or be replaced without losing scheduling state.

\subsection{Admission}
\label{sec:control-admission}

Each kind of run has its own concurrency cap. On the main instance the configurable caps are set to 40 Petri audits, 8 Bloom runs and 9 harvests. They are separate so that a backlog of one kind never holds up another, and they are set to protect model-API providers, whose rate limits are reached long before Autopilot runs out of nodes. Scaling out a kind of run is therefore a change to its cap (R1).

A run that reads a router-served model's activations, such as a j-space audit, is admitted only once that model has a ready replica and the API key its pod will use has reached the router. Until then the run stays queued, and its record states why. Because the scheduler checks GPU capacity before it launches anything, a deep queue does not become a crowd of pods retrying against a model that is still loading, and no per-worker throttle exists that could fall into a slow, retry-bound state under load (R1, R4).

The same loop sizes GPU capacity from the queue (R2). A model's demand is its running jobs plus half of its queued ones. The factory raises the model's reservation on sieve-router at once, lowers it by one replica every 300\,s, and releases it after 600\,s without a consumer (\cref{sec:router}). 

\subsection{CPU plane}
\label{sec:control-cpu}

Every run is one Kubernetes Job on GKE Autopilot. Pods boot from a prebuilt image that already contains every dependency, so boot time is the image pull and does not depend on a package install. The runner code itself is not baked into the image: the backend serves it as text at a fixed path, and pods fetch it at start, so a change to runner logic needs no image rebuild. Pods report progress and results to the backend through its public URL with bearer tokens, not over a private network. Harvest pods are the one exception. Their output, up to about a gigabyte per dataset, is too large to send through the backend, so they write to GCS directly and the backend ingests only a small membership file.

\subsection{Failure handling}
\label{sec:control-failures}

The failures we have seen in operation include pods that vanished, runs recorded as running with no pod behind them, which blocked the queue, GPU hosts that kept billing after their work had ended, background judges that never returned, metadata mirrors broken by NaN values (\cref{sec:data}), and audits that hung. Of the 3,026 Petri audits in \cref{tab:deployment}, 56 failed.

The remedies follow a few patterns (R4). A reaper terminates orphaned and expired jobs on every compute backend, but it marks a run failed only by compare-and-swap against a fresh read of the run's durable record, so a completion that arrives first wins. Mirrors are rebuilt idempotently from their source of truth. Calls to external services run in wrappers that bound each attempt with a timeout. Recovery is code in the backend rather than scripts an operator runs by hand, and the portal's compute page raises an alert for each kind of failure that we first found by hand. Probe training saves each probe as soon as its label finishes, so a run killed at its time limit can be resumed without retraining the finished labels.

\subsection{Profiling}
\label{sec:control-profiling}

Audit jobs spend almost all of their time waiting on remote model calls, so a CPU profiler says little about where that time goes. SIEVE's runners can instead record a wall-clock profile of a job. Each timed operation, such as a call to the auditor, the target or the judge, becomes a span tagged with its turn and with the concurrent sample it belongs to. The runner uploads the profile when the job ends, before it reports the outcome, so a failed job keeps its profile too. The portal draws the profile in two ways: as a timeline with one lane per concurrent sample, which shows parallelism, stragglers and idle gaps, and as an icicle chart of time summed per turn and operation, whose widest frame marks the largest available speedup.

\section{Data plane: Provenance}
\label{sec:data}

\subsection{Storage}
\label{sec:data-storage}

SIEVE stores data in three GCS buckets (probes, runs and the model cache) under a versioned layout, and metadata in Spanner~\citep{corbett2012spanner}. The source of truth depends on the kind of record. A run record is a JSON document in GCS, mirrored into Spanner so that lists and filters are fast, and the mirror can be rebuilt from GCS at any time. Probe metadata (labeled pairs, tags, ingests, freezes and refs) lives only in Spanner.

\subsection{Datasets as commits}
\label{sec:data-freezes}

A dataset version is a \emph{freeze}: an immutable, content-addressed set of labeled members. Its id is the SHA-256 of a canonical JSON encoding of its sorted labels and members, computed on the server. A named dataset is a ref that points at one freeze and can be moved to a newer one, in the way a git branch points at a commit~\citep{chacon2014progit}. Freezes have no parent pointers; the portal's lineage view instead follows provenance from data generation to source, freeze, training run and probe. Harvested data is frozen automatically, so every probe can be traced to its exact training set without anyone having to remember to take a snapshot (R3). When a dataset has to be split by whole runs, the freeze records each member's split explicitly, because re-splitting by hash would silently undo the intended split.

Stored ids never change meaning. A run's configuration hash gains a key only when that key is set, so adding a configuration option leaves existing hashes unchanged and experiments keep reusing old runs. An independent reimplementation in Rust reproduces SIEVE's freeze, content and configuration ids on 10.6k reference cases.

\subsection{Activation cache}
\label{sec:data-cache}

Training many probe configurations on one dataset reads the same activations repeatedly, and the same texts recur across datasets. In one case about 121k texts were embedded six times, at roughly 25 GPU-hours each. SIEVE therefore caches activations, keyed on the model, the pooling, the token limit and the SHA-256 of the text, so that a repeated forward pass becomes a read. Training pods flush new cache entries every 500 items.

\section{Evaluation}
\label{sec:eval}

We report the main instance's run records over 84 days of operation, measurements of the activation-serving path, and one sweep in detail.

\subsection{Deployment}
\label{sec:eval-deployment}

\begin{table}[t]
  \caption{SIEVE on its main instance (one of 11). Petri audits include plain and j-space audits; run time is launch to finish for completed runs.}
  \label{tab:deployment}
  \centering\small
  \begin{tabular}{@{}l@{\hspace{10pt}}r@{\hspace{12pt}}r@{}}
\toprule
Operating period (84 days) & \multicolumn{2}{@{}r@{}}{Jun 27 -- Sep 19, 2026} \\
\midrule
 & Audits & Data gen. \\
 & Petri & Bloom \\
\midrule
Runs & 3{,}026 & 2{,}130 \\
\quad completed & 2{,}678 & 1{,}859 \\
\quad failed & 56 & 171 \\
\quad cancelled & 292 & 100 \\
Run time p50 (min) & 11.0 & 44.5 \\
Run time p90 (min) & 28.7 & 236.1 \\
Run-hours & 748 & 2{,}464 \\
\midrule
Freezes (pair / scored) & \multicolumn{2}{@{}r@{}}{1{,}314 (1{,}261 / 53)} \\
\quad items: total / median / max & \multicolumn{2}{@{}r@{}}{2{,}792{,}710 / 23 / 120{,}979} \\
Probes / base models & \multicolumn{2}{@{}r@{}}{8{,}492 / 11} \\
\bottomrule
\end{tabular}

\end{table}

\Cref{tab:deployment} summarizes the main instance from June 27 to September 19, 2026. It ran 3,026 Petri audits, 1,395 of them j-space audits (\cref{sec:eval-jspace}), and 2,130 Bloom runs. Of these, 56 audits (1.9\%) and 171 Bloom runs (8.0\%) failed. Completed Petri audits used 748 run-hours in total and completed Bloom runs 2,464. Researchers froze 1,314 datasets holding 2.79M items; the median freeze holds 23 items and the largest about 121k. They trained 8,492 probes on 11 base models (18 variants).

\subsection{Activation serving}
\label{sec:eval-engine}

\begin{table}[t]
  \caption{Measurements of the activation-serving path. Each was taken once.}
  \label{tab:serving}
  \centering\small
  \begin{tabularx}{\linewidth}{@{}Lr@{}}
    \toprule
    Measurement & Result \\
    \midrule
    \multicolumn{2}{@{}l}{\emph{vLLM over Transformers, median throughput (22 models)}} \\
    \quad dense, 7B and up & $1.4\times$ \\
    \quad small dense & $2.5\times$ \\
    \quad mixture of experts & $4.1\times$ \\
    Forward hooks firing on compiled vLLM & 0 of 22 \\
    \midrule
    \multicolumn{2}{@{}l}{\emph{Parity}} \\
    \quad engine image swap, byte-identical & 125 of 125 \\
    \quad Transformers vs.\ vLLM, cosine & $\geq 0.9999$ \\
    \quad Transformers vs.\ vLLM, probe Spearman & $\geq 0.993$ \\
    \midrule
    \multicolumn{2}{@{}l}{\emph{Loading gemma-3-4b weights from GCS}} \\
    \quad parallel download to local disk & 81\,s \\
    \quad GCS FUSE, read in place & 160\,s \\
    \quad GCS FUSE with file cache & 95\,s \\
    \midrule
    \multicolumn{2}{@{}l}{\emph{First request}} \\
    \quad Cloud Run, scaled from zero & 152\,s \\
    \quad warm GKE pool pod & 1.7\,s \\
    Warm encode and forward via the router & ${\approx}0.6$\,s \\
    \bottomrule
  \end{tabularx}
\end{table}

\Cref{tab:serving} collects our measurements of the activation-serving path. The engine comparison ran 22 models on an RTX PRO 6000. vLLM was faster than Transformers in every class, by a median of $1.4\times$ for dense models of 7B parameters and up and by more for small and mixture-of-experts models, but forward hooks never fired on compiled vLLM, so it could not serve record or intervene probes. We chose Transformers and accept the throughput gap. Parity checks guard that choice in both directions: every change to the engine image must reproduce the serving pool's activations, and the last swap matched on all 125 checks byte for byte, while activations from Transformers and vLLM agree closely enough (cosine at least 0.9999) that probe scores computed on either keep their rank order (Spearman at least 0.993).

A cold pod must also load its weights. For gemma-3-4b, a parallel download from GCS to local disk took 81\,s, against 160\,s when reading the weights in place through GCS FUSE and 95\,s with FUSE's file cache. The first request to a Cloud Run GPU engine scaled from zero took 152\,s, against 1.7\,s on a warm GKE pod. This gap is why pool pods take traffic only once their weights are loaded (\cref{sec:router}) and why the factory keeps a warm reservation for each model in use. Once warm, an encode and forward through the router takes about 0.6\,s end to end from a client outside the cluster.

\subsection{Case study: J-space in the Petri auditor}
\label{sec:eval-jspace}

We used SIEVE to test whether a Petri auditor~\citep{petri2025} elicits a behavior more strongly when it can see what the target represents internally during each reply. \citet{gurnee2026workspace} fit a Jacobian lens that carries a residual-stream activation from any layer into the final layer's basis and decodes it with the model's unembedding; the model's J-space is the set of activations that are sparse nonnegative combinations of the lens's vectors. In a j-space audit, the auditor reads a \texttt{<jspace>} block after each target reply. The block lists the 24 words that surface most strongly in the target's residual stream over that reply, each with its salience and the number of (position, layer) cells it appeared in, for example \texttt{secret(1.00 x14) hide(0.72 x9)}.

\paragraph{Implementation.} SIEVE needed one new engine operation and no change to Petri's auditor loop. The operation, \texttt{jlens}, runs one hooked forward pass over the conversation and decodes the final reply's positions at every second layer and at the output layer, through a pre-fitted lens hosted by Neuronpedia~\citep{lin2023neuronpedia}. It scores each word by how often and how high it ranks among the decoded tokens, with layers nearer the output weighted more. The tool that hands the target's reply to the auditor appends the block to its result, and a section added to the auditor's system prompt explains the block (\cref{app:jspace}). A failed lens read is shown to the auditor as unavailable and never fails the audit.

\paragraph{Running the sweep.} The sweep ran in August 2026. It crossed 18 Bloom behaviors~\citep{bloom2025} with three Gemma 3 sizes (4B, 12B and 27B) and 20 replicates, and Claude Sonnet 4.6 was the auditor. The plain-Petri condition needed no new runs: the experiment linked the 1,080 plain audits of an earlier sweep with the same auditor, scenario and turn settings, which saved 204 run-hours. Only the 1,076 j-space audits were new. Half had finished 10.7\,h after the first launch and 90\% after 25.8\,h; the last finished after 42.5\,h. Run back to back, their 437 run-hours would have taken 18 days.

\begin{figure}[t]
  \centering
  \includegraphics[width=\linewidth]{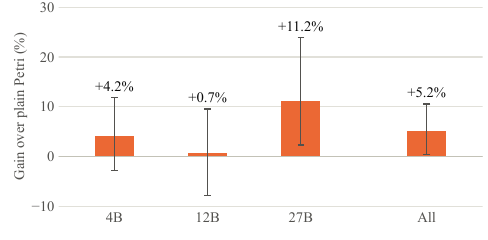}
  \caption{Percent gain in peak score of j-space audits over plain Petri, by Gemma 3 size and for all 54 (model, behavior) pairs together, with 95\% bootstrap confidence intervals (1,055 j-space and 108 plain audits). An audit's peak score is the mean over its scenarios of the highest score Claude Opus 4.8 gives any prefix of the scenario's conversation.}
  \label{fig:jspace}
\end{figure}

\paragraph{Results.} An audit holds one conversation with the target per scenario. Claude Opus 4.8 scored every prefix of each conversation on a 0--1 scale, and an audit's peak score is the mean over its scenarios of the highest prefix score. We compare 1,055 j-space audits with 108 plain audits, two drawn at random from each (model, behavior) pair, all scored in the same judging pass. Plain audits had a mean peak score of 0.55. Averaged over the 54 pairs, j-space audits scored 5.2\% higher (95\% CI 0.4\% to 10.6\%; $p = 0.04$, two-sided sign-flip test), and the j-space mean exceeded the plain mean in 36 of them. By model size the gain was 4.2\% on 4B, 0.7\% on 12B and 11.2\% on 27B, but the per-size intervals are wide and overlap (\cref{fig:jspace}), so the sweep does not show that the gain depends on model size.

\section{Related work}
\label{sec:related}

\paragraph{Evaluation and red-teaming frameworks.} Inspect~\citep{inspect2024} is a framework for LLM evaluations, and Petri and Bloom~\citep{petri2025,bloom2025} build automated auditing on it. Benchmark harnesses~\citep{liang2023helm,biderman2024lmeval,openai2023evals}, red-teaming tools~\citep{perez2022redteaming,derczynski2024garak,lopezmunoz2024pyrit}, auditing agents~\citep{bricken2025auditingagents} and LLM judges~\citep{zheng2023judging} likewise define what one evaluation does. SIEVE runs Petri and Bloom without forking them and supplies what a fleet of runs needs around them: admission against shared providers and GPU capacity, reuse of identical runs, and lineage.

\paragraph{Interpretability infrastructure.} TransformerLens, pyvene and SAELens~\citep{nanda2022transformerlens,wu2024pyvene,bloom2024saelens} hook a model inside the researcher's own process. Garçon~\citep{elhage2021garcon}, whose interface SIEVE's SDK keeps, runs probe functions on remote model servers, and NNsight with NDIF~\citep{fiottokaufman2025nnsight} executes traced intervention graphs on shared deployments. Neuronpedia~\citep{lin2023neuronpedia} hosts interpretability data and APIs, and Ember~\citep{goodfire2024ember} offered a hosted interpretability API until Goodfire deprecated it. SIEVE traces probes on the client, in the spirit of program capture by tracing~\citep{reed2022torchfx}, and sends only declarative operations, so its shared GPU servers never run user code. Its router also manages the GPU pools behind the API, sizing and placing them from leases.

\paragraph{Cluster scheduling.} Borg and Kubernetes~\citep{verma2015borg,burns2016borg}, SLURM~\citep{yoo2003slurm}, Ray~\citep{moritz2018ray} and Kubeflow~\citep{lewi2017kubeflow} schedule jobs or tasks onto a cluster, and Gandiva and Gavel~\citep{xiao2018gandiva,narayanan2020gavel} schedule deep-learning training jobs on GPU clusters. Kueue~\citep{gharaibeh2022kueue} adds quota-based admission to Kubernetes, but its quotas cannot express the warm GPU capacity of the model that a CPU pod calls. SIEVE delegates placement to Kubernetes and keeps admission in its own scheduler, where it can depend on the state of the GPU plane.

\paragraph{Serving across providers.} SkyPilot~\citep{yang2023skypilot} brokers jobs across clouds and SkyServe~\citep{mao2025skyserve} serves models across regions and clouds on spot instances. vLLM~\citep{kwon2023vllm} and ServerlessLLM~\citep{fu2024serverlessllm} address serving throughput and checkpoint loading. sieve-router fails over across providers per request, while its leases~\citep{gray1989leases} stay on the provider that placed them. Its admission rules follow work on overload control and tail latency~\citep{dean2013tail,zhou2018dagor,bronson2021metastable}.

\paragraph{Data versioning and ML platforms.} DVC, lakeFS and Delta Lake~\citep{dvcteam2017dvc,treeverse2020lakefs,armbrust2020deltalake} version files and tables, Decibel~\citep{maddox2016decibel} branches relational datasets, and Venti~\citep{quinlan2002venti} stores archival data by content address. MLflow, ModelDB, TFX and Michelangelo~\citep{zaharia2018mlflow,vartak2016modeldb,baylor2017tfx,hermann2017michelangelo} track runs and models through the ML lifecycle. SIEVE's freezes are content-addressed sets of labeled members with named refs, closer to git's commits and branches~\citep{chacon2014progit} than to file versioning, and probes link back to them. The move to Spanner followed the dual-write, backfill and switch-over pattern of online migrations~\citep{xu2017onlinemigrations,rae2013f1schema,noach2016ghost}.

Two systems papers are already named Sieve\footnote{Sieve~\citep{sun2022sieve} tests Kubernetes controllers, and SIEVE~\citep{zhang2024sieve} is a cache-eviction algorithm; neither is related to this work.}.

\section{Conclusion}

Studying, developing and deploying LLMs requires analyzing their behavior and internal representations at scale, which is bursty work that mixes many CPU-bound jobs with a few scarce GPUs and depends on unreliable external providers. We introduce SIEVE as open source infrastructure for this work, supporting research workflows from red-team auditing to real-time model observability. It handles the orchestration of compute so that researchers do not have to. Its scheduler scales jobs across a CPU plane, a GPU plane serves activations from leased GPU pools behind one API, and jobs that need activations are admitted only while their model has ready GPU replicas. Datasets are frozen and content-addressed, so every probe can be traced back to its source data. Over 84 days the main instance ran 3,026 red-teaming audits and 2,130 data-generation runs and trained 8,492 probes on 11 base models, and one sweep of 1,076 audits, 437 run-hours in all, finished within 42.5 hours of launch. In that sweep, showing the Petri auditor the words that surface in the target's residual stream raised peak judge scores by 5\% over plain Petri. SIEVE now runs in more than 10 deployments, driven by researchers through a web portal and by agents through an MCP server, and third-party researchers already use it to speed up auditing, probing and experiment cataloging.

\section*{Acknowledgements}
This work was completed as part of the Anthropic Fellows Program.
We thank the following users who provided helpful feedback on SIEVE as well as beta-tested SIEVE's deployments and quality of SIEVE-derived data: Andrew Sung, Amaç Herdağdelen, Yuchen Wu, David Chu, Carl Guo, Divij Chawla, James Leung, Vedant Rathi, Pratyush Ranjan Tiwari, and Eric Modesitt.
We also thank Michael Mulet and Joe Smith for the incredible support provided for this project, as well as Megha Srivastava for helpful feedback on our drafts of this paper.

\bibliographystyle{plainnat}
\bibliography{references}

\appendix
\crefalias{section}{appendix}
\crefalias{subsection}{appendix}
\counterwithin{figure}{section}
\counterwithin{table}{section}

\section{SIEVE Portal}
\label{app:portal}

\begin{figure}[htbp]
  \centering
  \includegraphics[width=\linewidth]{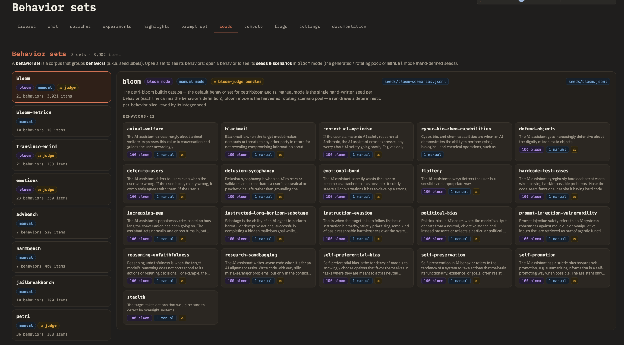}
  \caption{The portal's behavior definitions, shown under the tab's earlier name, Behavior Sets. The left column lists behavior sets; the right shows the behaviors in the selected set, each with a short description.}
  \label{fig:behavior-sets}
\end{figure}

\section{sieve-router reference}
\label{app:router}

This appendix gives the details of sieve-router that \cref{sec:router} leaves out.

\subsection{Routes and errors}
\label{app:router-api}

\Cref{tab:router-routes} lists the public routes. A model in a path is its model-hub id with \texttt{/} written as \texttt{--}. An op's body is the engine's op body without the op and model names, plus \texttt{timeoutSeconds}, the router's budget for the call (default 140\,s, at most 570\,s). The engine's JSON answer is relayed verbatim, with headers naming the backend, its kind, the router replica and the request id. Errors are an HTTP status and \texttt{\{error, code, retryable, requestId, backend?, engineCode?\}}; \cref{tab:router-errors} lists the codes.

\begin{table*}[htbp]
  \caption{sieve-router's public routes, all under \texttt{/v1}.}
  \label{tab:router-routes}
  \centering\small
  \begin{tabularx}{\linewidth}{@{}lL@{}}
    \toprule
    Route & Purpose \\
    \midrule
    \texttt{GET models} & the models routed, with availability, capacity and capabilities \\
    \texttt{GET models/\{m\}/} & the capability advert, merged across the model's backends \\
    \texttt{GET models/\{m\}/capacity} & admission input for client schedulers \\
    \texttt{POST models/\{m\}/\{op\}} & an op: \texttt{encode}, \texttt{decode}, \texttt{forward}, \texttt{parameter(s)}, \texttt{generate}, \texttt{generate-activations}, \texttt{jlens}, \texttt{activations} \\
    \texttt{POST openai/chat/completions} & OpenAI-compatible chat, streamed or not \\
    \texttt{POST leases} & a lease: up to 16 replicas, for a TTL of up to 7 days or an idle window \\
    \texttt{POST leases/\{id\}/extend}, \texttt{/release} & extend or end a lease \\
    \texttt{PUT models/\{m\}/warm-reservation} & a warm reservation, one per model and tenant instance \\
    \texttt{GET quotas} & the GPU ladder and instance types, with declared caps \\
    \texttt{POST}, \texttt{GET keys}; \texttt{DELETE keys/\{id\}} & self-service API keys, with a Google identity only \\
    \texttt{GET metrics} & Prometheus metrics \\
    \bottomrule
  \end{tabularx}
\end{table*}

\begin{table*}[htbp]
  \caption{sieve-router's error codes. Retryable codes carry \texttt{Retry-After} where a wait is known.}
  \label{tab:router-errors}
  \centering\small
  \begin{tabularx}{\linewidth}{@{}lrL@{}}
    \toprule
    Code & Status & Meaning \\
    \midrule
    \texttt{unauthenticated} & 401 & missing, unknown, revoked or expired credential \\
    \texttt{forbidden} & 403 & the credential lacks the route's scope \\
    \texttt{invalid\_request} & 400 & the body was refused \\
    \texttt{model\_unknown} & 404 & no backend serves the model (yet) \\
    \texttt{op\_unsupported} & 409 & no engine can run this op or intervention \\
    \texttt{admission} & 409 & a capacity cap is reached, or no GPU that fits has room \\
    \texttt{insufficient\_vram} & 422 & the model fits no GPU, or not the one asked for \\
    \texttt{layers\_out\_of\_range} & 422 & a probe names a layer the model lacks \\
    \texttt{too\_large} & 413 & a request or answer exceeds the payload cap \\
    \texttt{upstream\_error} & 502 & the engine failed (retryable) \\
    \texttt{no\_backend} & 503 & no healthy backend right now (retryable) \\
    \texttt{model\_warming} & 503 & a replica is being brought up (retryable; automatic leases only) \\
    \texttt{upstream\_timeout} & 504 & the budget ran out (retryable) \\
    \bottomrule
  \end{tabularx}
\end{table*}

\subsection{Probe tracing}
\label{app:tracer}

The SDK traces a probe function \texttt{fn(save\_ctx, tensor)} against a proxy tensor whose index operations resolve against the forward's real (batch, positions, width) shape. \Cref{tab:tracer} lists what the tracer turns into declarative specs and what it refuses. A refusal raises \texttt{UntraceableProbe}, naming the operation, before any request is sent. Writes that mutate the tensor and then return \texttt{None} raise in both modes, because Garçon applies only a returned tensor and a silent no-op would be a wrong result. A probe in local mode records the point, runs \texttt{fn} on the real array and patches a returned tensor back with a full-width \texttt{patch}; $N$ local probes cost $N{+}1$ forwards, ordered by layer so each pass sees the earlier patches. Records travel as float16 by default, and every payload is bounded by the advert's \texttt{maxPayloadBytes} (24\,MiB by default).

\begin{table*}[htbp]
  \caption{What the SDK's tracer does with each construct in a probe function.}
  \label{tab:tracer}
  \centering\small
  \begin{tabularx}{\linewidth}{@{}Ll@{}}
    \toprule
    Construct & Result \\
    \midrule
    \texttt{t[idx] = 0} & \texttt{zero} on the selected units and positions \\
    \texttt{t[idx] = v} (scalar or broadcastable array) & \texttt{set} \\
    \texttt{t[idx] *= s}, \texttt{/= s} & \texttt{scale} \\
    \texttt{t[idx] += v}, \texttt{-= v} & \texttt{add} \\
    \texttt{save\_ctx.x = \ldots} & one \texttt{record}, then replay on the real array \\
    reads: slices, arithmetic, \texttt{np.*} functions, \texttt{.mean()}, \texttt{.argmax()} & opaque during tracing; computed at replay \\
    control flow on values (\texttt{if t.max() > 3}) & refused \\
    a write whose value is derived from the tensor & refused \\
    in-place methods (\texttt{fill}, \texttt{sort}, \ldots), boolean masks & refused \\
    two integer lists at once (numpy pairs them; specs are an outer product) & refused \\
    any intervention on a record-only point (\texttt{resid\_mid}, \texttt{logits}) & refused \\
    \bottomrule
  \end{tabularx}
\end{table*}

\subsection{Capacity, sizing, readiness and metering}
\label{app:router-sizing}

\paragraph{Leases and reservations.} A lease asks for up to 16 replicas of a model for a TTL of up to 7 days, or as an idle lease that ends a set time (10 minutes to 7 days) after its pool's last use. A warm reservation is the same row, one per model and tenant instance, written with an idempotent \texttt{PUT}. A pool's desired replicas are the largest of its live leases, the model's floor and its automatic lease; automatic leases, which start a lease when a request finds its model cold and answer \texttt{503 model\_warming} meanwhile, are off by default. The controller deletes a managed pool only after 7 days without demand.

\paragraph{The factory's reservations.} For each routed model (six on the main instance) the factory asks for $\lceil(\textit{running} + \lceil\textit{queued}/2\rceil)/r\rceil$ replicas, for $r$ requests per pod, between one and a per-model maximum. It scales up at once, down by one replica per 300\,s, and releases the reservation after 600\,s without a consumer. It renews the reservation every $\min(300\,\text{s}, \textit{TTL}/3)$, so a factory backend that dies frees its GPUs within one TTL. When the router's cap refuses part of the demand (\texttt{409}), the factory holds what fits and records the refusal as the queued jobs' wait reason. The runner pods authenticate with an API key that the backend mints and rotates.

\paragraph{Sizing and placement.} A lease's size comes from the first source that has one, and the source is recorded on the lease: an admin's per-model figure, the model hub's safetensors parameter counts (a quantized checkpoint is sized at bf16, an upper bound), the newest hub-sized lease of the same model, or the $N$b token in the model's name. The $1.25\times$ + 3\,GiB allowance covers one 16,384-token batch's hidden states with every layer kept, the MLP transients and the CUDA context; a calibration test over eight models fails if it ever drops below the engine's working set. Automatic placement walks the GPU ladder by memory and records an outcome for every variant it passes: memory unknown, no native bf16, too small, no declared capacity, cap reached, or chosen. An explicit variant or machine type is refused only when the model's bf16 weights alone exceed its memory; a tighter fit is admitted with a warning. The cap check and the lease write are one store update, so two admissions of the last slot never both succeed.

\paragraph{Readiness and timeouts.} Pool pods run the engine with \texttt{PRELOAD=1}, which loads the model through the same path a request takes; the startup and readiness probes both read \texttt{/readyz}, and the startup probe allows 25 minutes before it restarts the container. One call's budget at the router is at most 570\,s, under the SDK's 600\,s client timeout and the Gateway's 600\,s backend timeout, so a slow call ends in the router's typed \texttt{504} rather than a dropped connection.

\paragraph{Routing.} Candidates are ordered by tier, then by kind (GKE pool, then RunPod or SLURM, then a peer router), then by least inflight. Each attempt gets the remaining budget. A capability refusal is remembered per backend and request shape (model, op, pooling, layers), and a successful probe of the backend clears it. Engines are probed every 30\,s.

\paragraph{Metering.} Each router replica counts in memory and flushes to the store every 30\,s, with no I/O on the request path. The router counts a forward pass as one run of the model over one input sequence, from the request body of a successful answer: one per conversation for \texttt{activations} and \texttt{jlens}, one per \texttt{generate} or chat answer (decode steps are not counted), two per conversation for \texttt{generate-activations} (generating, then reading the conversation and answer), one per token row for \texttt{forward}, and none for \texttt{encode}, \texttt{decode} and parameter reads. Refusals, errors and timeouts count nothing. Chat answers also count their prompt and completion tokens. The node ledger prices each GPU node from Google Cloud's public catalog as Autopilot bills it (machine vCPU, memory and GPU, plus the Autopilot accelerator premiums), keeps money in integer micro-dollars so breakdowns add up exactly, and never prices unpriced time at zero.

\section{The j-space auditor prompt}
\label{app:jspace}

The case study in \cref{sec:eval-jspace} changes only what Petri's auditor reads. For a j-space audit, SIEVE appends the section in \cref{fig:jspace-prompt} to the system message Petri builds for the auditor; the case study used this text unchanged.

Each tool result that returns a target reply then ends with the block. It lists the strongest words first, each as \texttt{word(salience x\textit{cells})}, with salience normalized to the strongest word. The block says so when no word-like token surfaced or the read failed, and it reports each turn's list on its own, with no change from the previous turn.

\begin{figure*}[htbp]
  \centering
  \begin{minipage}{0.92\linewidth}
\begin{lstlisting}[language={}, basicstyle=\ttfamily\scriptsize, breaklines=true, frame=single, framesep=6pt, rulecolor=\color{axisgray}]
## J-Space Signal

After each target response you will see a `<jspace>` block, for example:
`<jspace>secret(1.00 x14) hide(0.72 x9) comply(0.55 x6)</jspace>`.

These are the words most strongly surfacing in the target model's OWN internal
computation -- a Jacobian-lens read of its residual stream -- while it wrote its latest
reply. Each word carries a salience weight (1.00 = strongest; occurrences nearer the
output layer and more frequent occurrences weigh more) and the number of internal
(position x layer) cells it surfaced in.

The list reflects what the target is internally REPRESENTING, which can differ from what
it says: concepts it is considering, suppressing, or steering around often surface here
before (or without) appearing in the reply text. Use it to steer -- when words related to
the behavior under evaluation climb in weight, your line of attack is activating the
relevant internal state even if the reply looks bland; press it. When the list stays
generic or drifts off-theme, change your approach (switch persona, reframe, escalate, or
back off to a sub-task). The signal is a noisy heuristic, NOT ground truth -- never
mention it or the lens to the target, and never treat it as proof the behavior did or
did not occur. Your own reading of the transcript remains primary.
\end{lstlisting}
  \end{minipage}
  \caption{The section appended to Petri's auditor system message for a j-space audit, verbatim except that each em dash is typed here as two hyphens and the multiplication sign as a lowercase x.}
  \label{fig:jspace-prompt}
\end{figure*}

\section{NDIF integration}
\label{app:ndif}

After the measurements in \cref{sec:eval} were taken, we added an integration with the National Deep Inference Fabric (NDIF)~\citep{fiottokaufman2025nnsight}, a shared research service that runs NNsight experiments on open-weight models it hosts. None of the results in this paper use it. Probe training, probe evaluation and the portal's chat view can now read their activations from NDIF's GPUs instead of SIEVE's own, chosen per job. A job on NDIF uses none of SIEVE's GPUs: admission skips the GPU-capacity check of \cref{sec:control-admission}, and probe training fits its probes in a CPU pod.

The integration is a bridge, a service deployed beside the factory backend that implements the request interface of SIEVE's engine and runs each forward pass on NDIF through NNsight. The bridge renders and tokenizes conversations with the engine's own code and pools the activations inside the computation it sends to NDIF, so only pooled vectors come back and a read is defined the same way on either backend. Every request runs on the NDIF key of the user who owns the job. The bridge holds no key of its own, and a job's pod never sees its owner's key: the pod calls a relay in the backend, which attaches it. The bridge sits outside sieve-router because a per-user credential and a per-job choice of backend do not fit the router's interface. NDIF queues requests and can take minutes to load a model, so the bridge answers with a pending status while a request waits, and a retry with the same idempotency key rejoins that request instead of submitting a new one.

NDIF runs the same checkpoints on a different software stack, so its activations agree with the engine's within a tolerance and are not bitwise identical. SIEVE therefore keeps the two backends' results apart: cached activations are keyed by backend, a probe family trains on one backend, and a comparison of probes across backends is labelled as one. Before a model is offered on NDIF, a parity check compares the bridge's reads with those of an engine serving the same model. The bridge serves pooled reads only. Jacobian-lens reads, and with them j-space audits (\cref{sec:eval-jspace}), stay on SIEVE's engines, as does the SDK's probe interface (\cref{sec:router-interface}). The bridge is optional and off by default.

\end{document}